\documentclass{article}
\usepackage{iclr2027_conference,times}
\usepackage{amsmath,amsfonts,bm}

\def\eqref#1{equation~\ref{#1}}

\def\1{\bm{1}}

\DeclareMathAlphabet{\mathsfit}{\encodingdefault}{\sfdefault}{m}{sl}
\SetMathAlphabet{\mathsfit}{bold}{\encodingdefault}{\sfdefault}{bx}{n}

\usepackage{hyperref}
\usepackage{url}
\usepackage{graphicx}
\usepackage{booktabs}
\usepackage{multirow}
\usepackage{array}
\usepackage{amsmath}
\usepackage{float}
\title{FactorLLM1.0 Technical Report}
\newcommand{\authorname}[2]{\textbf{#1}\textsuperscript{#2}}
\newcommand{\labheader}{\raisebox{-0.2ex}{\includegraphics[height=1.1em]{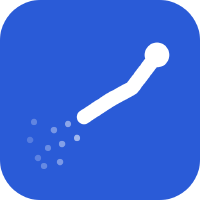}}\hspace{0.55em}\textbf{AlphaEnd Labs}}
\hypersetup{pdfauthor={Yuehan Jin, Ziyang Xu, Kaiqi Zhong, Xiyuan Zhang, Gaochen Wu, Junhui Liu, Dingbin Huang, Hengyu Zhang, Yu Lei, Ze Gong, Dongting Xie, Zixiao Zhao, Junqing He, Yi Pang, Zhiyi Chen, Min Yang}}
\author{\parbox{\dimexpr\textwidth-2\tabcolsep\relax}{\normalfont\fontfamily{lmr}\selectfont\raggedright
\authorname{Yuehan Jin}{1,2}\quad
\authorname{Ziyang Xu}{3}\quad
\authorname{Kaiqi Zhong}{4}\quad
\authorname{Xiyuan Zhang}{5}\\
\authorname{Gaochen Wu}{6}\quad
\authorname{Junhui Liu}{7}\quad
\authorname{Dingbin Huang}{1,6,8}\quad
\authorname{Hengyu Zhang}{9}\\
\authorname{Yu Lei}{10}\quad
\authorname{Ze Gong}{1}\quad
\authorname{Dongting Xie}{11,12}\quad
\authorname{Zixiao Zhao}{13}\\
\authorname{Junqing He}{1}\quad
\authorname{Yi Pang}{1}\quad
\authorname{Zhiyi Chen}{6}\quad
\authorname{Min Yang}{1,6,*}\\[0.4em]
\textsuperscript{1}Shenzhen Institutes of Advanced Technology, Chinese Academy of Sciences\\
\textsuperscript{2}University of Chinese Academy of Sciences\\
\textsuperscript{3}Peking University\\
\textsuperscript{4}The Chinese University of Hong Kong, Shenzhen\\
\textsuperscript{5}Tsinghua Shenzhen International Graduate School\\
\textsuperscript{6}Shenzhen University of Advanced Technology\\
\textsuperscript{7}School of Management, Wuhan University of Technology\\
\textsuperscript{8}Shenzhen University\\
\textsuperscript{9}Department of Computer Science, Cornell University\\
\textsuperscript{10}Independent Researcher\\
\textsuperscript{11}University of Science and Technology of China\\
\textsuperscript{12}Suzhou Institute for Advanced Research, University of Science and Technology of China\\
\textsuperscript{13}The University of Hong Kong\\[0.3em]
{\footnotesize
\nolinkurl{yh.jin@siat.ac.cn}, \nolinkurl{ziyangxu25@stu.pku.edu.cn}\\
\nolinkurl{225020621@cuhk.edu.cn}, \nolinkurl{xiyuan-zhang26@mails.tsinghua.edu.cn}\\
\nolinkurl{gaochen.thu@gmail.com}, \nolinkurl{unhui_liu@whut.edu.cn}\\
\nolinkurl{suat26060434@stu.suat-sz.edu.cn}, \nolinkurl{hz827@cornell.edu}\\
\nolinkurl{sean.yu.lei@gmail.com}, \nolinkurl{ze.gong@siat.ac.cn}\\
\nolinkurl{xiedongting@mail.ustc.edu.cn}, \nolinkurl{u3683888@connect.hku.hk}\\
\nolinkurl{jq.he3@siat.ac.cn}, \nolinkurl{pangyi1026@gmail.com}\\
\nolinkurl{chenzhiyi@suat-sz.edu.cn}, \nolinkurl{yangmin@suat-sz.edu.cn}\\
\textsuperscript{*}Corresponding author: \nolinkurl{yangmin@suat-sz.edu.cn}
}
}}
\iclrfinalcopy
\newcommand{\best}[1]{\textbf{#1}}
\newcommand{\second}[1]{\underline{#1}}
\begin{document}
\maketitle
\fancyhead[L]{\labheader}
\begin{center}
\scriptsize
\href{https://huggingface.co/alphaend-labs}{https://huggingface.co/alphaend-labs}\\
\href{https://modelscope.cn/organization/alphaendlabs}{https://modelscope.cn/organization/alphaendlabs}\\
\href{https://github.com/alphaend-labs/factorllm-benchmark}{https://github.com/alphaend-labs/factorllm-benchmark} \\ \href{https://github.com/alphaend-labs/alpha-kernel}{https://github.com/alphaend-labs/alpha-kernel}
\end{center}
\begin{abstract}
We introduce FactorLLM1.0, an effort to build a high-performing large language model for the specialized task of quantitative factor mining. We construct diverse reasoning-oriented training data from three complementary sources: financial research reports, public factor libraries with operator documentation, and backtest-screened distillation from strong language models. We use supervised fine-tuning (SFT) to adapt Qwen3.8-27B. To evaluate both factor-mining knowledge and the quality of generated factors, we present FactorLLM-Benchmark, built from our data and our Alpha-Kernel backtesting engine. The benchmark measures basic knowledge, answer completeness and explainability, and factor performance under full, incremental, and standalone evaluation. Small-data experiments show that several 200-example variants improve over the base model on important benchmark dimensions, although the strongest API model remains ahead on the reported aggregate metrics. These results motivate broader controlled experiments on data composition and post-training. We release the fine-tuned model weights and FactorLLM-Benchmark.
\end{abstract}

\begin{figure}[H]
  \centering
  \includegraphics[width=\textwidth]{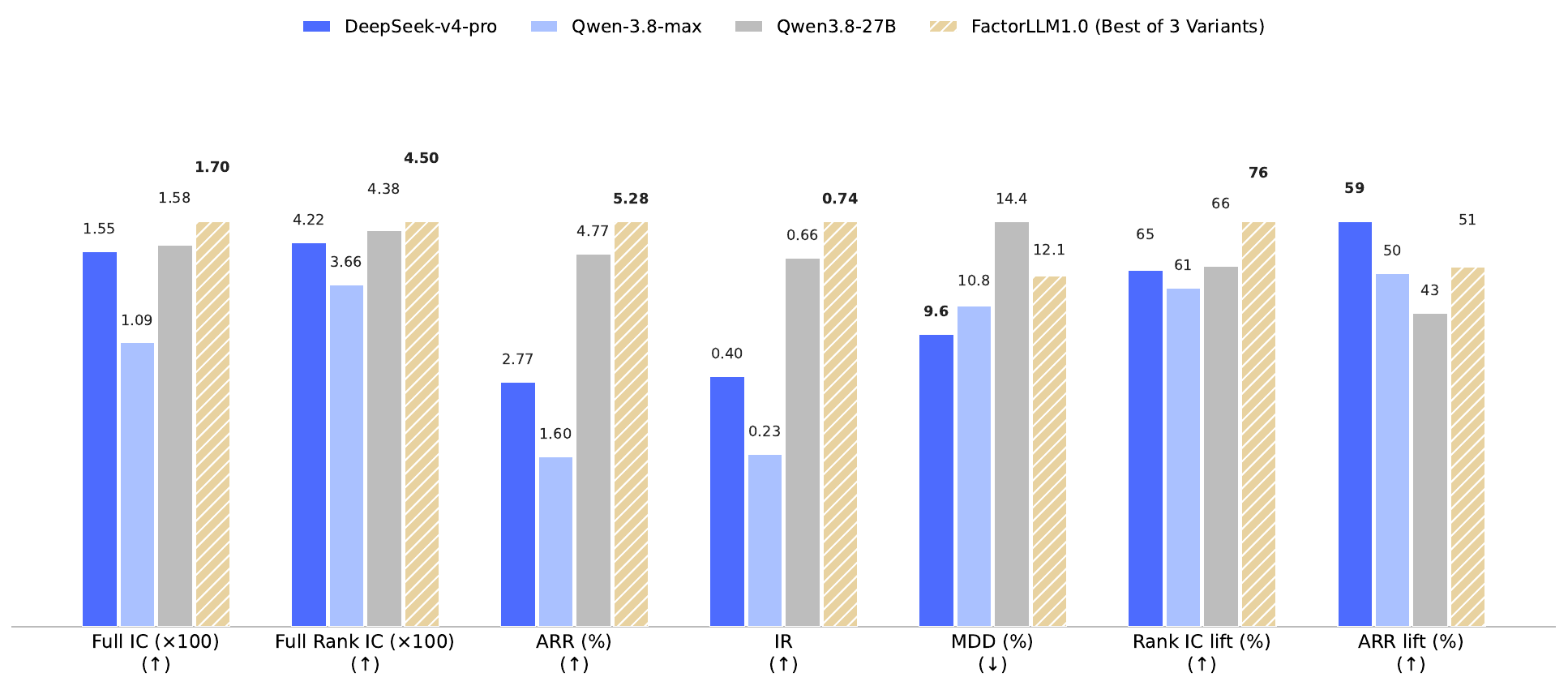}
  \caption{FactorLLM-Benchmark overview across API models, the Qwen3.8-27B base model, and FactorLLM1.0. For each metric, FactorLLM1.0 reports the strongest value among Report, Library, and Distill variants.}
  \label{fig:results-overview}
\end{figure}

\section{Introduction}
Quantitative factor mining turns a research hypothesis into a measurable signal. Researchers must identify relevant evidence, map it to available financial fields, select valid operators, express the construction as an executable formula, and assess its incremental value. General-purpose language models can produce fluent explanations and code, but a useful factor-mining system must also preserve formula semantics and generate expressions that can be evaluated against market data.

\subsection{Related Work}
Research on quantitative factors includes hand-designed libraries, algorithmic search, and interactive language-model systems. The 101 Formulaic Alphas provide a widely used expression collection, and Qlib supplies an open research and evaluation framework for quantitative investment \citep{kakushadze2016,qlib2020}. AutoAlpha searches factor spaces with evolutionary methods. AlphaForge uses generative modeling to propose factors and dynamically combine them. Alpha-GPT instead keeps a researcher in the loop and translates a stated research idea into candidate expressions \citep{zhang2020autoalpha,shi2025alphaforge,wang2025alphagpt}. These systems advance factor discovery, while their primary contribution is search or interaction rather than a unified reasoning corpus grounded in report evidence, formula semantics, and auditable evaluation.

Financial language models such as BloombergGPT and FinGPT adapt language models to broad financial tasks \citep{wu2023bloomberggpt,yang2023fingpt}. Financial QA datasets add report-grounded supervision. FinQA and TAT-QA cover numerical reasoning over financial reports, ConvFinQA adds conversational multi-step reasoning, and BizBench and FinDABench assess broader financial reasoning and data analysis. FinTextQA and FinLFQA evaluate longer answers with source attribution, while DocFinQA extends questions to full financial documents \citep{finqa2021,tatqa2021,convfinqa2022,bizbench2024,findabench2025,fintextqa2024,docfinqa2024,finlfqa2025}. These resources improve financial reading and answer generation. Their tasks generally provide a fixed question and reference answer. They offer less direct supervision for proposing an executable factor from a research relationship, explaining the construction from evidence, or testing whether the candidate adds value beyond a factor library.

\begin{figure}[t]
\centering
\includegraphics[width=\textwidth]{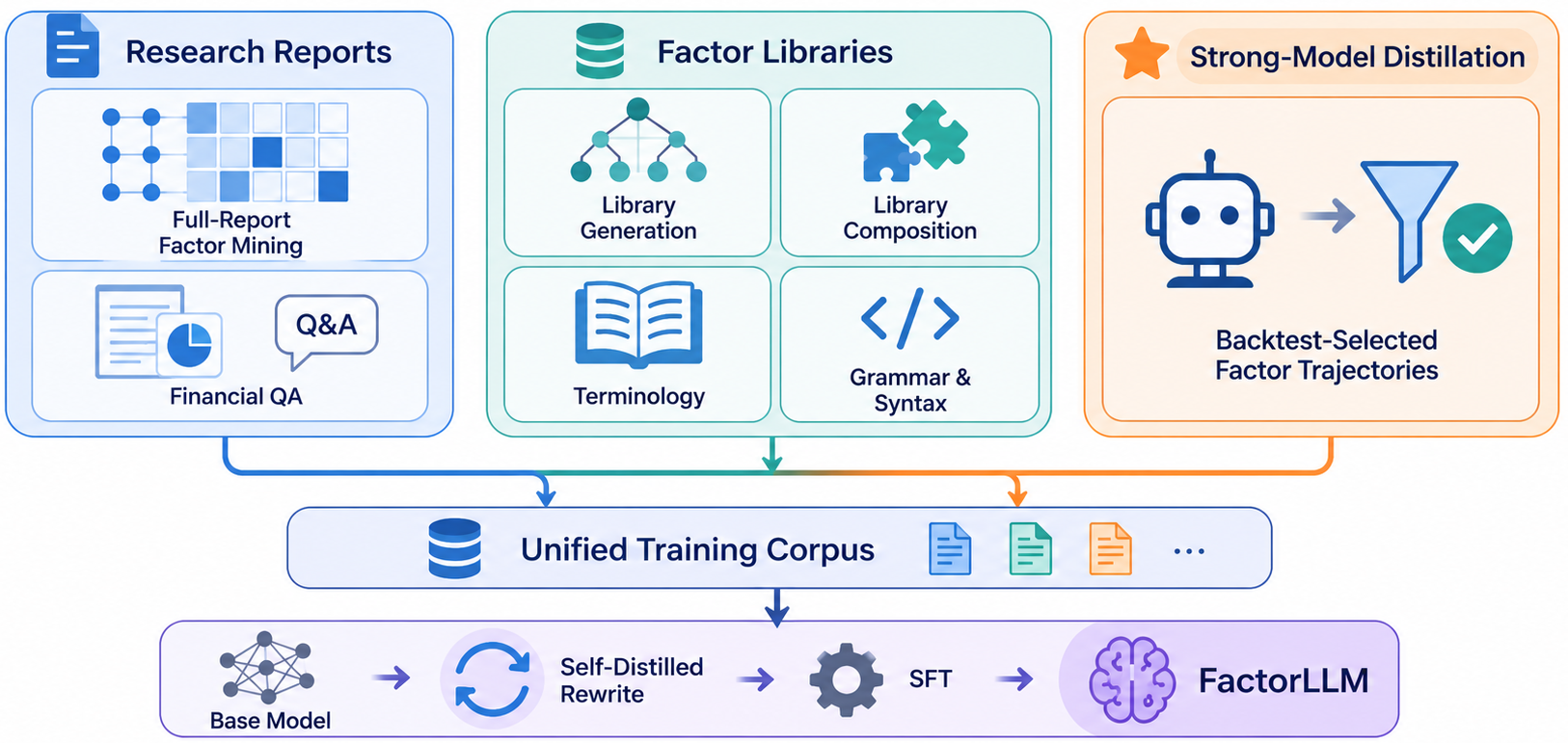}
\caption{Overview of FactorLLM1.0. The upper three panels group the seven data types by source family: report-derived factor-mining tasks and financial QA, factor-library generation, composition, terminology and syntax, and backtest-selected strong-model trajectories. All types are unified into one training corpus and used for self-distilled rewriting followed by supervised fine-tuning of the base model.}
\label{fig:overview}
\end{figure}

FactorLLM1.0 addresses this generation-and-verification gap with three complementary sources: research reports, public factor libraries and field/operator definitions, and proposals from strong language models that are screened through backtesting. These sources produce seven data types, which are unified for supervised fine-tuning; Figure~\ref{fig:overview} summarizes the data and training pipeline. For the report-derived data, we introduce a novel factor-relation-based data construction method. For the data derived from public factor libraries and field/operator definitions, we construct a large corpus of foundational data that encodes basic domain knowledge. For the distillation source, traditional logit-level knowledge distillation transfers a teacher’s predictive behavior, whereas Distilling Step-by-Step and Orca leverage teacher-generated rationales, and Self-Instruct generates and filters synthetic instructions \citep{hinton2015,hsieh2023distill,mukherjee2023orca,wang2023selfinstruct}. By contrast, our teacher-generated factor proposals undergo an additional factor-level empirical screen.

We fine-tune Qwen3.8-27B with supervised fine-tuning (SFT), using LoRA for parameter-efficient adaptation \citep{zheng2024llamafactory,hu2022lora}. The evaluation suite, FactorLLM-Benchmark, combines automatic formula checks, judge-based answer assessment, and Alpha-Kernel backtests. Our contributions are a seven-type factor-mining corpus, a benchmark that assesses both explanations and executable factors, and an initial comparison of three 200-example source-specific SFT variants.

\section{Data Construction}
The data pipeline represents factor mining as linked steps from evidence to an evaluated expression. Report-derived examples encode research context and factor relationships. Library-derived examples teach executable primitives and formula construction. Strong-model distillation adds candidate reasoning traces, while backtesting provides a quantitative filter. Table~\ref{tab:data} lists the seven data types and distinguishes each source collection from its nested experiment subset.

\subsection{Research-Report Mining: From Documents to Auditable Factor Tasks}
The report-derived factor-mining set can be written as
\begin{equation}
\mathcal{D}_{\mathrm{report}}=\{(q_i,c_i,a_i,e_i):r_i\in\mathcal{R}_{120},\;\rho_i\ne\{\},\;e_i\subset r_i\},
\end{equation}
where $q_i$ is the learner-facing query, $c_i$ is the chain-of-thought derivation, $a_i$ is the reference answer, $r_i$ is a selected report, $\rho_i$ is a non-null factor relation, and $e_i$ is the supporting evidence retained for audit.
\paragraph{Document preparation and factor extraction.} We begin with a corpus of more than 1,800 financial research reports. After screening for direct relevance to factor construction, 120 reports are routed to the factor-mining pipeline. PDF reports are converted to Markdown so that headings, paragraphs, tables, and formula notation can be processed together. The ingestion stage checks encoding and document structure, preserves formulas and tables, and divides the report into sections. This is important because the downstream task depends on locating the context in which a factor was proposed, not merely extracting an isolated name.

A low-temperature structured extraction pass identifies factors with explicit mathematical definitions and records their IDs, names, expressions, variables or fields, windows, categories, descriptions, data sources, construction methods, and section locations. The extraction implementation requests JSON output and caps unusually long report input to a bounded text window. It retains factor metadata as a structured intermediate artifact, so a later query can point to the source expression and the section in which it appeared. Reports without a sufficiently explicit factor definition do not become formula-grounded examples simply because a model can infer a plausible formula from prose.

\paragraph{Relationship discovery and evidence recovery.} A report may contain a family of factors whose relationship is the central research idea: one factor may decompose another, modify a baseline, substitute a statistic while keeping the same construction pattern, or validate an earlier signal. To represent this structure, the pipeline constructs an $N\times N$ relationship matrix over extracted factors. The model analyzes one source factor against the remaining factors; known reverse relations are filled or checked through a relation map, and the process is saved incrementally so a long report can resume after interruption. Each nontrivial relation stores its type, direction, description, confidence, and snippets of supporting text. A relation classified as absent does not produce a mining task.

For every retained pair, the splitter locates supporting sections from several evidence routes: text snippets supplied by the relation record, the factors' recorded section locations, and sections containing both factor identifiers. It deduplicates and restores original section order. It stores both a raw evidence version and a cleaned version. The cleaning rules remove numerical backtest results such as explicit IC, ICIR, win-rate, and annualized-return values while preserving qualitative statements and the construction rationale. This separation serves two purposes: the training target remains traceable to the report, while a query or answer is less likely to reveal a numerical performance label that would turn a discovery task into metric copying.

\paragraph{Query construction and answer targets.} The query generator uses the source factor, relationship type, relationship description, and cleaned evidence to formulate an open-ended construction request. The reference target factor is available to the generator as a goal, but its name and expression are explicitly withheld from the learner-facing query. A post-generation check searches for target-factor identifiers and expression fingerprints; forbidden report-referencing phrases are also rejected or retried. Thus, the question exposes what a researcher could reasonably know at the start (for example, a seed formula or a desired modification) while holding back the target expression.

A reference answer is then written against the query and recovered report evidence. It follows a stable three-part contract: (i) design rationale, (ii) final factor expression, and (iii) an explanation of factor meaning. The answer generator checks that these sections are present and that the answer does not refer to the source as a report or paper, which would make the response dependent on hidden context. Failed outputs receive corrective retries; unresolved cases are kept as failed/empty records for later inspection rather than silently treated as successful targets.

A separate CoT pass constructs a seven-step derivation from the query, answer, and bounded source evidence. The steps are intended to bridge the task statement and the final expression: identify the objective and known information, consider candidate constructions, compare alternatives, justify the selected transformation, and arrive at the target expression with its interpretation and limitations. The validator requires the core step sequence and rejects source-attribution leakage. This makes the reasoning trace an explicit, inspectable field rather than an unstructured preface to the answer.

\paragraph{Quality review and traceability.} The report pipeline records intermediate artifacts, including extracted factors, relation matrices, raw and cleaned evidence segments, queries, answers, and CoT. The full-report collection is listed in Table ~\ref{tab:data}. The quality-control protocol includes a two-reviewer manual audit for gold examples, with uncertain cases excluded from gold status. Each row retains report and segment identifiers, factor-pair metadata, the relation label, source expressions, and evidence text where available, enabling a reviewer to trace a target back through the construction stages.

\begin{table}[t]
\caption{Seven data types and source-corpus sizes. Parenthetical counts denote nested quality-selected or experiment subsets and are not additional records.}
\label{tab:data}
\centering\scriptsize

\begin{tabular}{p{0.21\linewidth}p{0.37\linewidth}r}
\toprule
Source family & Data type & Records \\
\midrule
Research reports & Full-report factor-mining query, CoT, and answer & 694 \\
Research reports & Financial QA from remaining reports & 35,796 \\
Factor libraries & Library generation (718 quality-selected; 61 sampled) & 1,932 \\
Factor libraries & Library composition with reasoning (139 sampled) & 779 \\
Factor libraries & Basic data terminology & 469 \\
Factor libraries & Basic data grammar and syntax & 845 \\
Strong-model distillation & Backtest-selected factor trajectories & 680 \\
\bottomrule
\end{tabular}
\end{table}

\subsection{Financial QA from the Remaining Reports}
We represent each grounded QA example as
\begin{equation}
\mathcal{D}_{\mathrm{QA}}=\{(q_i,p_i,a_i):p_i\in\mathcal{R}\setminus\mathcal{R}_{120},\;p_i\models a_i\},
\end{equation}
so the answer $a_i$ is supported by its report passage $p_i$.
The financial QA branch uses reports outside the factor-mining subset. It teaches answerable knowledge about financial research without requiring a new executable expression. Like FinQA, TAT-QA, and ConvFinQA, it grounds questions in report content; the questions emphasize methods, mechanisms, entities, and qualitative findings rather than numerical backtest results \citep{finqa2021,tatqa2021,convfinqa2022}. A two-pass workflow first converts PDFs to structured Markdown, repairs encoding and tables, and divides content into topical sections. A planning pass identifies subjects, methods, and entities, then distributes questions across predefined forms and topic areas. An answering pass receives the question and its supporting passage, writes a concise standalone answer, and checks that the answer can be recovered from that passage. Candidate QA pairs are scored and filtered before inclusion. The resulting dataset broadens the model's financial research vocabulary beyond factor formulas.

\subsection{Factor-Library Data: Executable Primitives, Generation, and Composition}
We define the library generation data as:
\begin{equation}
\mathcal{D}_{\mathrm{gen}}
=
\left\{
(q_i,c_i,a_i,f_i):
q_i\in\mathcal{Q}_{\mathrm{gen}},\;
f_i\in\mathcal{F}_{\mathrm{lib}},\;
\operatorname{parse}(f_i)=1
\right\},
\end{equation}
where $q_i$ is the generation query that specifies the research objective, the available field and operator vocabulary, and any formula constraints; $c_i$ is the chain-of-thought derivation; $a_i$ is the explanation of the construction and meaning of $f_i$; $f_i$ is the executable target factor expression in the factor-library closure;  $\mathcal{Q}_{\mathrm{gen}}$ is the set of generation queries; $\mathcal{F}_{\mathrm{lib}}$ is the set of executable factor expressions defined over the available fields and documented operators; and $\operatorname{parse}(f_i)=1$ indicates that $f_i$ can be parsed into a valid expression tree. The library composition data is represented as:
\begin{equation}
\mathcal{D}_{\mathrm{comp}}
=
\left\{
(q_i,c_i,a_i,f_i^{(1)},f_i^{(2)},f_i):
q_i\in\mathcal{Q}_{\mathrm{comp}},\;
f_i^{(1)},f_i^{(2),f_i}\in\mathcal{F}_{\mathrm{lib}},\;
\operatorname{parse}(f_i)=1
\right\},
\end{equation}
where $f_i^{(1)}$ and $f_i^{(2)}$ are the two known component expressions provided to the model; the superscripts $(1)$ and $(2)$ index the first and second component, respectively; $f_i$ is the complete target expression assembled from the components; $a_i$ is the explanation of the composed factor; $\mathcal{Q}_{\mathrm{comp}}$ is the set of composition queries.

\paragraph{Sources and representation.} The library corpus combines public factor collections, including Alpha101, Alpha1049, Alpha158, Alpha360, and Alpha191-style collections, with field and operator definitions associated with Qlib and WorldQuant BRAIN. Qlib provides the documented source for its Alpha158 and Alpha360 features \citep{qlib2020}. Each expression is represented through its formula tree, primitive fields, operators, windows, source library, and theme. Where the formula can be parsed, an abstract syntax tree (AST) provides a common representation for validation, decomposition, operator counting, and normalization. 

\paragraph{Generation and composition.} A generation prompt states a research objective, the available field and operator vocabulary, and any formula constraints. Its target pairs an executable factor with an explanation of its construction and meaning. The preparation pipeline parses library expressions into ASTs, recursively extracts reusable components, tracks source identifiers, and limits expression complexity. Candidate examples are assessed for query clarity, answer correctness, and reasoning quality. Invalid formulas and explanations that misstate signal direction are removed, and duplicate targets are collapsed after formula normalization.

Composition tasks use a different input contract. They provide two known components and a desired operation or research objective, then ask for a complete expression and explanation. The components can come from a common library or be described through field and operator definitions. This teaches the model to assemble a valid signal from known primitives rather than only retrieve or restate a complete formula. The two task formats share the same formula vocabulary while testing different construction operations.

\paragraph{Normalization and quality review.} Formula normalization maps equivalent expression spellings to canonical forms and merges duplicate targets while retaining source identifiers and duplicate counts. Records are labeled by their role, including standalone signals and component or mask expressions, so selection expressions are not misrepresented as predictive factors. A language model drafts explanations from the formula, fields, and source context. Rule checks and a second model review test whether the explanation matches the expression, describes the computation accurately, and avoids unsupported claims about profitability. Flagged examples are revised or routed to manual review.

\subsection{Terminology and Grammar as Foundation Data}
The syntax supervision follows a small expression grammar over fields and operators:
\begin{equation}
\mathcal{D}_{\mathrm{grammar}}
=
\left\{
(q_i,c_i,a_i,k_i,r_i,s_i):
q_i\in\mathcal{Q}_{\mathrm{grammar}},\;
a_i=\operatorname{fact}(k_i,s_i),\;
r_i=\operatorname{rat}(k_i,s_i)\;
\right\},
\end{equation}
where $q_i$ is the grammar or syntax query; $c_i$ is fixed chain-of-thought derivation; $a_i$ is the factual answer extracted from the official or source record;$k_i$ is the queried knowledge item, such as a field record, an operator record, an intermediate variable, an implementation note, a Qlib feature expression, an Alpha191 formula, or a factor-status record; $r_i$ is the concise rationale that names the knowledge family and source context and states how the source record answers the query;  $s_i$ is the source record or identifier; $\mathcal{Q}_{\mathrm{grammar}}$ is the set of grammar queries;  $\operatorname{fact}(k_i,s_i)$ denotes the factual answer for $k_i$ grounded in $s_i$; and $\operatorname{rat}(k_i,s_i)$ denotes the source-grounded rationale for $k_i$. While terminology examples pair a queried primitive with its source-grounded definition:

\begin{equation}
\mathcal{D}_{\mathrm{term}}
=
\left\{
(q_i,c_i,a_i,t_i,d_i,s_i):
q_i\in\mathcal{Q}_{\mathrm{term}},\;
t_i\in\mathcal{T},\;
d_i=\operatorname{def}(t_i,s_i)\;
\right\},
\end{equation}
where $t_i$ is the queried primitive or terminology item, such as a field, an operator, or a library-specific name; $d_i$ is the source-grounded definition of $t_i$; $s_i$ is the source record or identifier that supports $d_i$; $\mathcal{Q}_{\mathrm{term}}$ is the set of terminology queries; $\mathcal{T}$ is the set of primitive and terminology items;  and $\operatorname{def}(t_i,s_i)$ denotes the definition of $t_i$ grounded in source $s_i$.

The terminology dataset teaches definitions that factor generation depends on: field semantics, operator meanings, library-specific names, and other primitive concepts. Rather than expecting a model to infer these details from an expression, a question targets one knowledge item and the answer states the official or source-grounded definition. The terminology set supplies definitions used in factor-generation prompts and reference answers.

The grammar dataset operationalizes the expression language. Its collection covers 36 fields, 88 operators, 7 intermediate variables, 5 implementation notes, 518 Qlib feature expressions, 187 Alpha191 formulas, and 4 factor-status records. These records are drawn from documented sources and source code, including Qlib expression implementations and feature configurations. A deterministic template system groups knowledge by category and library/engine, selects among two or three prompt phrasings, and generates a short two-to-three-sentence rationale. Each rationale names the knowledge family and source context, then states how the official record answers the question. This fixed CoT construction favors consistency and factual provenance over elaborate free-form reasoning. The outputs use the same instruction/output convention as other SFT data, with the query as the instruction and the rationale followed by the factual answer.

\subsection{Strong-Model Distillation and Backtest Selection}
For query $q_i$, a teacher output contributes a training example only when its extracted factor passes the executable and empirical screens:
\begin{equation}
\mathcal{D}_{\mathrm{distill}}
=
\left\{
(q_i,c_i,a_i,f_i):
q_i\in\mathcal{Q}_{\mathrm{distill}},\;
f_i=\operatorname{extract}(a_i),\;
\operatorname{screen}_{\alpha\text{-kernel}}(f_i)=1
\right\},
\end{equation}
where $q_i$ is the factor-mining query; $c_i$ is the teacher-generated reasoning trace or rationale; $a_i$ is the teacher-generated explanatory answer containing the candidate factor; $f_i=\operatorname{extract}(a_i)$ is the factor expression extracted from $a_i$; $\mathcal{Q}_{\mathrm{distill}}$ is the set of distillation queries; and $\operatorname{screen}_{\alpha\text{-kernel}}(f_i)=1$ indicates that $f_i$ passes the Alpha-Kernel evaluation procedure. The screen denotes the project evaluation procedure rather than a claim of future profitability.

We construct a broad set of factor-mining prompts and query strong models, including DeepSeek and GPT systems, for candidate formulas and their reasoning. A generated answer is treated as a proposal, not a verified target. The evaluation workflow extracts the expression, checks that it can be parsed and computed, and applies the project's factor-performance screen. Only accepted proposals enter the curated training set. Each retained trajectory links the query with the accepted expression, relevant fields and operators, explanatory answer, reasoning trace, and evaluation status.

This is output-based distillation for SFT. Hinton et al. describe logit-level knowledge distillation, while Distilling Step-by-Step and Orca study rationale-bearing teacher outputs; Self-Instruct generates and filters synthetic instruction examples \citep{hinton2015,hsieh2023distill,mukherjee2023orca,wang2023selfinstruct}. FactorLLM adds an empirical factor screen to teacher-generated candidates. The screen defines inclusion in this dataset; it is not evidence of future profitability. The curated trajectory count is summarized in Table~\ref{tab:data}.

\paragraph{Unified sample structure.} The training conversion maps each task to an instruction and its target response to an output. Depending on the data type, records also retain evidence, formula, reasoning, source identifier, factor family, fields, operators, relation type, and review status. This common interface allows heterogeneous examples to be used in one SFT pipeline while preserving the context needed to audit individual records.

\subsection{Complementary Roles of the Data Sources}
The unified corpus is the union of the seven supervision types:
\begin{equation}
\mathcal{D}_{\mathrm{all}}=\mathcal{D}_{\mathrm{report}}\cup\mathcal{D}_{\mathrm{QA}}\cup\mathcal{D}_{\mathrm{gen}}\cup\mathcal{D}_{\mathrm{comp}}\cup\mathcal{D}_{\mathrm{term}}\cup\mathcal{D}_{\mathrm{grammar}}\cup\mathcal{D}_{\mathrm{distill}}.
\end{equation}
The three sources supervise different parts of the mining process. Reports connect hypotheses to evidence and relationships between factors. Libraries provide controlled practice with formula semantics, syntax, generation, and composition. Strong-model trajectories provide diverse candidate reasoning, and the performance screen favors formulas that can be evaluated under the project workflow. Together, these sources support both domain knowledge and end-to-end factor construction.\paragraph{Unified sample structure.} Across sources, an example may include a prompt, a reasoning trace, a final answer, and metadata such as source, factor family, expression, fields, operators, relationship type, and audit status. In the LlamaFactory conversion, the user-facing task is mapped to the instruction and the expected response is stored in the output; reasoning examples use an explicit \texttt{<think>} span where the source format supplies one. This shared interface makes heterogeneous supervision usable by one SFT pipeline while preserving the provenance needed to inspect how each target was constructed.

\section{Post-Training}
\subsection{Self-Distilled Data}
For an original supervised pair $(q,y)$, self-distillation creates a style-aligned target with the base checkpoint itself:
\begin{equation}
\tilde{y}=M_{\mathrm{Qwen3.8\text{-}27B}}(q,y),\qquad \mathcal{D}_{\mathrm{self}}=\{(q,\tilde{y})\}.
\end{equation}
Before SFT, we use the Qwen3.8-27B base checkpoint itself to rewrite training examples. The model receives the training task and its existing response, then produces a clearer response intended to remain compatible with the base model's output style. This is self-rewriting because the same Qwen3.8-27B checkpoint is both the model being adapted and the rewriting model. We do not use a separate teacher for this step. The rewrite is intended to preserve the task, evidence, and target expression while reducing abrupt differences in response form across report, library, and teacher-generated records.

This procedure differs from Self-Instruct, which generates and filters new tasks, and from rationale-distillation work that transfers teacher traces to a student. Here the task instances already exist and the base model rewrites their responses before SFT \citep{wang2023selfinstruct,zelikman2022star,hsieh2023distill,mukherjee2023orca}. Self-Refine iterates through self-feedback, while Self-Rewarding uses model judgments for preference optimization; neither procedure is part of this rewrite-and-SFT pipeline \citep{madaan2023selfrefine,yuan2024selfreward}. The reported experiments compare source-specific 200-example SFT variants. They do not compare original and rewritten versions under a controlled ablation, so they do not measure the effect of this preparation step. 

\subsection{Supervised Fine-Tuning}
SFT minimizes token-level negative log-likelihood on the rewritten instruction-response pairs:
\begin{equation}
\mathcal{L}_{\mathrm{SFT}}(\theta)=-\sum_{(q,\tilde{y})\in\mathcal{D}_{\mathrm{self}}}\sum_t\log p_\theta(\tilde{y}_t\mid q,\tilde{y}_{<t}).
\end{equation}
We use supervised fine-tuning to map factor-mining requests and available reasoning context to an interpretable answer and, where appropriate, an executable expression. Training uses LlamaFactory's instruction format. Examples with reasoning retain the reasoning span followed by the answer, while terminology and syntax items use concise responses. No reinforcement-learning stage is used. All prompts, rationales, target responses, benchmark questions, and judge prompts are in Chinese. The 8,192-token cutoff therefore applies to Chinese tokenized sequences.

All three controlled variants start from the Qwen3.8-27B checkpoint and use LoRA with rank 8 and all linear layers as targets. The LlamaFactory configuration uses the \texttt{qwen3\_5} template, an 8,192-token cutoff, per-device batch size 1, gradient accumulation of 4 steps, learning rate $1\times10^{-4}$, cosine scheduling, 10\% warmup, and 3 epochs. BF16 and gradient checkpointing are enabled. DeepSpeed ZeRO-3 is configured across two A6000 48-GB GPUs. The run uses 16 preprocessing workers, 4 data-loader workers, logging every 10 steps, and checkpoints every 100 steps. 

The controlled comparison uses 200 randomly selected records from each of three source pools: full-report mining, factor-library generation and composition, and strong-model distillation. Benchmark items are excluded from these training subsets. The table labels Report, Library, and Distill denote the three 200-example variants. The training aliases  are factorllm-1.0-qwen3.8-27b-report\footnote{\scriptsize\href{https://huggingface.co/alphaend-labs/factorllm-1.0-qwen3.8-27b-report}{https://huggingface.co/alphaend-labs/factorllm-1.0-qwen3.8-27b-report}\\ \href{https://modelscope.cn/models/alphaendlabs/factorllm-1.0-qwen3.8-27b-report}{https://modelscope.cn/models/alphaendlabs/factorllm-1.0-qwen3.8-27b-report}}, factorllm-1.0-qwen3.8-27b-library\footnote{\scriptsize\href{https://huggingface.co/alphaend-labs/factorllm-1.0-qwen3.8-27b-library}{https://huggingface.co/alphaend-labs/factorllm-1.0-qwen3.8-27b-library}\\ \href{https://modelscope.cn/models/alphaendlabs/factorllm-1.0-qwen3.8-27b-library}{https://modelscope.cn/models/alphaendlabs/factorllm-1.0-qwen3.8-27b-library}}, and factorllm-1.0-qwen3.8-27b-distill\footnote{\scriptsize\href{https://huggingface.co/alphaend-labs/factorllm-1.0-qwen3.8-27b-distill}{https://huggingface.co/alphaend-labs/factorllm-1.0-qwen3.8-27b-distill}\\ \href{https://modelscope.cn/models/alphaendlabs/factorllm-1.0-qwen3.8-27b-distill}{https://modelscope.cn/models/alphaendlabs/factorllm-1.0-qwen3.8-27b-distill}}. We report these fixed-budget single-source runs in the main comparison. Full-report and mixed-source runs use different data volumes or source mixtures, so they are outside this fixed-budget comparison. 

\section{Experiments}
\subsection{FactorLLM-Benchmark Design}
FactorLLM-Benchmark evaluates formula knowledge, structured modification, and open-ended factor mining. It contains 100 easy, 100 medium, and 50 hard items. Easy items comprise 73 composition and 27 generation tasks based on library generation and composition data. Medium items comprise 88 field-rewrite tasks, 8 parameter-rewrite tasks, and 4 composition tasks based on library generation and composition data, terminology and grammar data. Hard items are open-ended mining questions with reference relationships, expressions, and answer key points based on report-derived factor-mining data, library generation and composition data. Field and operator definitions support prompt construction and reference answers.

\paragraph{Easy and medium scoring.} The evaluation runner extracts candidate formulas, normalizes common aliases and syntax, and compares the result with the reference expression. A response is correct when a normalized expression matches directly or its parsed AST is equivalent.

\paragraph{Hard answer quality.} Completeness covers relevance, formula validity, constraint following, financial logic, explanation quality, risk awareness, and implementability. Explainability measures coverage of reference answer key points. All LLM-based judge scores, including completeness and explainability, are produced by DeepSeek-v4-pro using Chinese prompts. Because this model is also an API entrant, judge scores should be interpreted alongside backtest metrics.

\paragraph{Backtest protocol.} The rerun uses public CSI300 data accessed through Qlib, while portfolio backtesting is performed with Alpha-Kernel, our own backtesting engine, released at \footnote{\scriptsize\href{https://github.com/alphaend-labs/alpha-kernel}{https://github.com/alphaend-labs/alpha-kernel}}. FactorLLM-Benchmark and its evaluation code are released at \footnote{\scriptsize\href{https://github.com/alphaend-labs/factorllm-benchmark}{https://github.com/alphaend-labs/factorllm-benchmark}}. The factor model is LightGBM trained on 2016--2020. Each model is evaluated as a full factor library, by adding one candidate factor at a time to the Alpha158 baseline, and as individual factors. The full-library measures are IC and Rank IC, accompanied by ARR, IR, and maximum drawdown (MDD). The Mean Rank IC column is the mean over factors with a defined Rank IC. Valid factors count extractable expressions out of 50 hard questions. For MDD, smaller values indicate a shallower drawdown and are therefore ranked as better.

\subsection{Experimental Setup}
We report the Qwen3.8-27B base checkpoint and three single-source variants: Report, Library, and Distill. Report is trained on a random 200-example subset of the full-report mining data. Library is trained on 200 randomly selected examples from the factor-library generation and composition data. Distill is trained on 200 randomly selected examples from the strong-model distillation data. API evaluations include DeepSeek-v4-pro, Qwen-3.8-max, and Kimi-K3. The hard completeness and explainability judge is DeepSeek-v4-pro. Local models are deployed with vLLM and a maximum output length of 16,384 tokens. Some local responses are empty because the generation was truncated or did not contain an extractable factor. Such cases are excluded from judge scoring but remain in the 50-question denominator for valid-factor counts. Accuracy metrics are percentages. Completeness and explainability are reported on a 0--100 scale.

\begin{table}[H]
\caption{Knowledge and hard-answer evaluation. Accuracy is reported in percent. Completeness and explainability are scored from 0 to 100. Rankings are computed separately within API and local model groups.}
\label{tab:results}
\centering\scriptsize
\setlength{\tabcolsep}{12pt}

\begin{tabular}{lrrrr}
\toprule
Model & Easy & Medium & Completeness & Explainability \\
\midrule
\multicolumn{5}{c}{\textit{API models}} \\
DeepSeek-v4-pro & 31 & \second{88} & \second{93.1} & \second{65.6} \\
Qwen-3.8-max & \second{32} & \best{89} & 90.1 & 64.2 \\
Kimi-K3 & \best{49} & 86 & \best{98.6} & \best{75.0} \\
\midrule
\multicolumn{5}{c}{\textit{Local models}} \\
Qwen3.8-27B (base) & \second{46} & \second{87} & \second{97.5} & \second{71.8} \\
Report & \second{46} & 85 & 95.9 & \best{77.5} \\
Library & \best{57} & 86 & 95.7 & \second{72.1} \\
Distill & 45 & \best{88} & \best{97.8} & 68.6 \\
\bottomrule
\end{tabular}
\end{table}

\subsection{Results}
Table~\ref{tab:results} reports easy, medium accuracy and hard-answer quality. Table~\ref{tab:backtest-results} presents factor coverage and full-library backtest metrics. Table~\ref{tab:incremental-results} reports changes relative to the Alpha158 baseline. Within each table, bold marks the numerically highest value and underlining marks the second highest value, ranked separately for API and local models. For MDD, lower is better, so the best and second-best values are the smallest.

The local models reach 45--57 percent on Easy and 85--88 percent on Medium. Library has the highest Easy accuracy, 11 points above the base checkpoint. Distill has the highest local Medium score (88), one point above the base (87). On hard answers, Report has the strongest local explainability score, while Distill has the highest local completeness. The results show that source-specific fine-tuning changes capabilities unevenly rather than improving every metric at once. Kimi-K3 leads the API group on Easy, completeness, and explainability; Qwen-3.8-max leads API Medium accuracy.

\begin{table}[H]
\caption{Factor coverage and full-library backtest results. MDD is ranked with lower values considered better. Rankings are computed separately within API and local model groups.}
\label{tab:backtest-results}
\centering\scriptsize
\setlength{\tabcolsep}{3pt}

\begin{tabular}{lrrrrrrr}
\toprule
Model & Valid factors & Full IC & Full Rank IC & ARR (\%) & IR & MDD (\%) & Mean Rank IC \\
\midrule
\multicolumn{8}{c}{\textit{API models}} \\
DeepSeek-v4-pro & \second{49/50} & \second{0.0155} & \second{0.0422} & \second{2.77} & \second{0.40} & \best{9.6} & 0.0183 \\
Qwen-3.8-max & 44/50 & 0.0109 & 0.0366 & 1.60 & 0.23 & \second{10.8} & \best{0.0199} \\
Kimi-K3 & \best{50/50} & \best{0.0188} & \best{0.0440} & \best{8.06} & \best{1.13} & 11.7 & \second{0.0196} \\
\midrule
\multicolumn{8}{c}{\textit{Local models}} \\
Qwen3.8-27B (base) & \second{47/50} & 0.0158 & \second{0.0438} & \second{4.77} & \second{0.66} & 14.4 & \second{0.0186} \\
Report & 43/50 & \second{0.0162} & 0.0422 & 3.79 & 0.56 & \best{12.1} & \best{0.0195} \\
Library & 41/50 & \best{0.0170} & \best{0.0450} & 4.60 & 0.60 & 13.7 & 0.0177 \\
Distill & \best{48/50} & 0.0148 & 0.0401 & \best{5.28} & \best{0.74} & \second{12.4} & 0.0171 \\
\bottomrule
\end{tabular}
\end{table}

Kimi-K3 has the strongest API full-library ARR and IR, while Library leads the local group on full IC and full Rank IC. Distill has the strongest local ARR and IR, with a higher full-library ARR than the base model. These are single full-library backtest outcomes, and differences of roughly one or two percentage points in ARR should be read cautiously given the random-seed sensitivity described below. MDD favors DeepSeek-v4-pro within the API group and Report within the local group. Mean Rank IC identifies a different ordering from the full-library metrics, which indicates that average standalone signal and portfolio-level performance are not interchangeable.

\begin{table}[H]
\caption{Incremental changes after adding one factor to Alpha158. ARR changes are reported as mean change plus or minus the standard error across factors. Rankings use the reported means and are computed separately within API and local model groups.}
\label{tab:incremental-results}
\centering\scriptsize
\setlength{\tabcolsep}{7pt}

\begin{tabular}{lrrrr}
\toprule
Model & $\Delta$Rank IC & Rank IC lift & $\Delta$ARR (\% $\pm$ SE) & ARR lift \\
\midrule
\multicolumn{5}{c}{\textit{API models}} \\
DeepSeek-v4-pro & \second{+0.0005} & \second{65\%} & \best{+0.25 $\pm$ 0.11} & \best{59\%} \\
Qwen-3.8-max & \second{+0.0005} & 61\% & \second{+0.05 $\pm$ 0.14} & \second{50\%} \\
Kimi-K3 & \best{+0.0009} & \best{76\%} & -0.01 $\pm$ 0.12 & 40\% \\
\midrule
\multicolumn{5}{c}{\textit{Local models}} \\
Qwen3.8-27B (base) &  +0.0005 & 66\% & +0.06 $\pm$ 0.13 & 43\% \\
Report & +0.0005 & 60\% & -0.10 $\pm$ 0.16 & 42\% \\
Library & \best{+0.0007} & \best{76\%} & \best{+0.15 $\pm$ 0.13} & \best{51\%} \\
Distill & \second{+0.0006} & \second{71\%} & \second{+0.14 $\pm$ 0.13} & \second{50\%} \\
\bottomrule
\end{tabular}
\end{table}

The Alpha158 reference baseline was estimated by running LightGBM with 10 random seeds to account for column-sampling variability. Its Rank IC was 0.0310 on average (standard deviation 0.0006; range 0.0302--0.0323), and its ARR was 2.09\% on average (standard deviation 1.11 percentage points; range 0.56--3.90\%). The default seed 42 produced the highest baseline ARR, so using only that seed would have biased the incremental ARR comparison downward. We therefore define the changes in Table~\ref{tab:incremental-results} relative to the 10-seed mean.

All models show a positive mean incremental Rank IC, and 60--76\% of candidate factors improve Rank IC. The corresponding incremental ARR differences are small relative to their standard errors. Baseline ARR also has a standard error of about 0.35 percentage points across 10 seeds (1.11 divided by the square root of 10). Thus the incremental Rank IC results are more consistent evidence of added signal in this experiment, while the ARR changes remain within the observed noise range and do not establish statistically reliable differences among models.

\subsection{Qwen-3.8-max Reasoning-Effort Rerun}
We reran Qwen-3.8-max after identifying that the initial API configuration used \textbf{reasoning\_effort=low}, while DeepSeek-v4-pro had reasoning enabled and Kimi-K3 used maximum reasoning effort. The rerun changed Qwen-3.8-max to the provider's \textbf{reasoning\_effort=max}. Because long reasoning responses exceeded the prior 600-second timeout, the rerun used streaming requests and a timeout of 1,800 seconds. Easy, Medium, and Hard generation, DeepSeek-v4-pro judging, and all three backtests were rerun. We did not resample any returned answer or manually repair outputs; API-call failures such as timeouts were retried under the runner's resume procedure. The comparison below reports the original low-effort run and the completed max-effort rerun as two configurations of the same API model; these are diagnostic results, not separate models.

\begin{table}[H]
\caption{Qwen-3.8-max results under low and maximum reasoning effort. Hard judge scores use the same DeepSeek-v4-pro judge.}
\label{tab:qwen-effort-quality}
\centering\scriptsize

\begin{tabular}{lrrrr}
\toprule
Configuration & Easy & Medium & Completeness & Explainability \\
\midrule
Qwen-3.8-max (effort=low) & \best{32} & \best{89} & \best{90.1} & 64.2 \\
Qwen-3.8-max (effort=max) & 29 & 86 & 80.2 & \best{65.6} \\
\bottomrule
\end{tabular}
\end{table}

Table 5 shows similar Easy and Medium accuracy across reasoning settings, while the Hard judge scores use the stated nonempty-answer convention. Table 6 then compares extracted factor sets and full-library backtest outcomes.

\begin{table}[H]
\caption{Factor coverage and full-library backtest results for the two Qwen-3.8-max reasoning configurations.}
\label{tab:qwen-effort-backtest}
\centering\scriptsize

\begin{tabular}{lrrrrrrr}
\toprule
Configuration & Valid factors & Full IC & Full Rank IC & ARR (\%) & IR & MDD (\%) & Mean Rank IC \\
\midrule
Qwen-3.8-max (effort=low) & \best{44/50} & 0.0109 & 0.0366 & 1.60 & 0.23 & \best{10.8} & 0.0199 \\
Qwen-3.8-max (effort=max) & 29/50 & \best{0.0162} & \best{0.0433} & \best{4.19} & \best{0.51} & 20.0 & \best{0.0209} \\
\bottomrule
\end{tabular}
\end{table}

The full-library results combine candidate factors into one portfolio. Table 7 complements this view by evaluating the change from adding one candidate at a time to the Alpha158 baseline.

\begin{table}[H]
\caption{Incremental results relative to the 10-seed Alpha158 baseline (Rank IC 0.03098; ARR 2.093\%).}
\label{tab:qwen-effort-incremental}
\centering\scriptsize

\begin{tabular}{lrrrr}
\toprule
Configuration & $\Delta$Rank IC & Rank IC lift & $\Delta$ARR (\% $\pm$ SE) & ARR lift \\
\midrule
Qwen-3.8-max (effort=low) & \best{+0.0005} & 61\% & \best{+0.05 $\pm$ 0.14} & 50\% \\
Qwen-3.8-max (effort=max) & \best{+0.0005} & \best{66\%} & +0.04 $\pm$ 0.18 & \best{55\%} \\
\bottomrule
\end{tabular}
\end{table}

Increasing reasoning effort did not improve overall benchmark performance. Easy and Medium each fell by three points, a change that may fall within single-run sampling variation. On Hard, applying the local-model scoring convention excludes the 10 looped, near-empty responses from judge averages: completeness decreases from 90.1 to 80.2, while explainability increases slightly from 64.2 to 65.6. Valid-factor coverage falls from 44 to 29 out of 50, and the 10 looped responses provide no usable factor answer. Inspection of the max-effort outputs found 10 of 50 answers trapped in repetitive reasoning, consuming about 38,000 to 230,000 tokens before producing only a few final-answer characters. Median Hard output length increased from about 2,500 tokens at low effort to 13,600 tokens at max effort. Valid-factor coverage retains the 50-question denominator.

The max-effort run's full-library ARR was higher (4.19\% versus 1.60\%), but its MDD was also substantially larger (20.0\% versus 10.8\%). Incremental Rank IC was unchanged at +0.0005, while the ARR changes (+0.05\% and +0.04\%) are small relative to their standard errors. The higher full-library ARR does not establish that maximum reasoning effort improves factor quality; the valid-factor set fell from 44 to 29, so the two portfolio results are based on different candidate sets.

Easy scoring was not changed in this rerun. The formula matcher treats a denominator with an added \texttt{+1e-12} as different from the reference in some cases, despite its use as numerical protection. Under supplementary normalization that ignores this term, previous Easy scores rose for several models, including API systems. We retain the original scoring rule for consistency and interpret Easy accuracy as exact normalized-formula matching under that rule.
\subsection{Discussion}
The new results reveal a clear separation between task accuracy, explanation quality, and portfolio metrics. Library fine-tuning most improves Easy formula questions, while Report fine-tuning leads local explainability. Distill produces the strongest local full-library ARR and IR, but it does not lead on full Rank IC or single-factor Rank IC. These patterns support using multiple complementary evaluation axes instead of a single aggregate score.

Against the Qwen3.8-27B base, the selected fine-tuned variants improve specific areas: Library raises Easy accuracy and full-library Rank IC, Report raises explainability and Mean Rank IC, and Distill raises completeness, valid-factor coverage, ARR, and IR. No one variant dominates the base across all measurements. Kimi-K3 leads most API backtest metrics, although DeepSeek-v4-pro has the shallower MDD and remains the judge for answer-quality scores. The judge/model overlap and the single-seed full-library runs limit how strongly these comparisons can be interpreted.

\section{Limitations}
This rerun reports one result per model configuration, and the full-library portfolio backtest remains sensitive to LightGBM sampling. The incremental ARR estimates include per-factor standard errors and use a 10-seed Alpha158 baseline, but the study does not establish significant between-model ARR differences. DeepSeek-v4-pro serves as both an evaluated model and the hard-answer judge, and no second-judge or human agreement study is included. The benchmark uses one market universe and one portfolio protocol, so performance does not establish robustness across markets, regimes, capacity, or live execution.

\section{Conclusion}
The rerun shows that FactorLLM1.0's data sources produce complementary, metric-specific effects. Library fine-tuning most improves basic formula accuracy and full-library Rank IC; Report fine-tuning yields the strongest local explainability; Distill has the strongest local full-library ARR and IR. All model groups show positive mean incremental Rank IC for factors added to Alpha158, with 60--76\% of candidate factors improving Rank IC. Incremental ARR differences remain within the baseline and per-factor noise ranges, so they should not be interpreted as reliable model rankings.

Kimi-K3 is the strongest API model on most reported backtest measures, while the fine-tuned Qwen3.8-27B variants improve on the base in selected knowledge, explanation, factor-coverage, and portfolio metrics. The gains are not uniform and do not establish that a single data source or training recipe is best overall. Larger, repeated evaluations with diversified judges and additional market protocols are needed to test whether these improvements generalize.

\bibliographystyle{iclr2027_conference}
\bibliography{references}

@misc{kakushadze2016,
  author = {Kakushadze, Zura},
  title = {101 Formulaic Alphas},
  year = {2016},
  eprint = {1601.00991},
  archivePrefix = {arXiv},
  primaryClass = {q-fin.PM},
  url = {https://arxiv.org/abs/1601.00991}
}

@misc{qlib2020,
  author = {Yang, Xiao and Liu, Weiqing and Zhou, Dong and Bian, Jiang and Liu, Tie-Yan},
  title = {Qlib: An AI-oriented Quantitative Investment Platform},
  year = {2020},
  eprint = {2009.11189},
  archivePrefix = {arXiv},
  primaryClass = {q-fin.GN},
  url = {https://arxiv.org/abs/2009.11189}
}

@misc{hinton2015,
  author = {Hinton, Geoffrey and Vinyals, Oriol and Dean, Jeff},
  title = {Distilling the Knowledge in a Neural Network},
  year = {2015},
  eprint = {1503.02531},
  archivePrefix = {arXiv},
  primaryClass = {stat.ML},
  url = {https://arxiv.org/abs/1503.02531}
}

@inproceedings{zheng2024llamafactory,
  author = {Zheng, Yaowei and Zhang, Richong and Zhang, Junhao and Ye, Yanhan and Luo, Zheyan},
  title = {{LlamaFactory}: Unified Efficient Fine-Tuning of 100+ Language Models},
  booktitle = {Proceedings of the 62nd Annual Meeting of the Association for Computational Linguistics (Volume 3: System Demonstrations)},
  year = {2024},
  pages = {400--410},
  url = {https://aclanthology.org/2024.acl-demos.38/}
}

@article{zhang2020autoalpha,
  author = {Zhang, Tianping and Li, Yuanqi and Jin, Yifei and Li, Jian},
  title = {AutoAlpha: An Efficient Hierarchical Evolutionary Algorithm for Mining Alpha Factors in Quantitative Investment},
  journal = {arXiv preprint arXiv:2002.08245},
  year = {2020},
  url = {https://arxiv.org/abs/2002.08245}
}

@article{yang2023fingpt,
  author = {Yang, Hongyang and Liu, Xiao-Yang and Wang, Christina Dan},
  title = {FinGPT: Open-Source Financial Large Language Models},
  journal = {arXiv preprint arXiv:2306.06031},
  year = {2023},
  url = {https://arxiv.org/abs/2306.06031}
}

@inproceedings{finqa2021,
  author = {Chen, Zhiyu and Chen, Wenhu and Smiley, Charese and Shah, Sameena and Borova, Iana and Langdon, Dylan and Moussa, Reema and Beane, Matt and Huang, Ting-Hao and Routledge, Bryan and Wang, William Yang},
  title = {{FinQA}: A Dataset of Numerical Reasoning over Financial Data},
  booktitle = {Proceedings of the 2021 Conference on Empirical Methods in Natural Language Processing},
  year = {2021}, pages = {3697--3711}, doi = {10.18653/v1/2021.emnlp-main.300},
  url = {https://aclanthology.org/2021.emnlp-main.300/}
}

@inproceedings{tatqa2021,
  author = {Zhu, Fengbin and Lei, Wenqiang and Huang, Youcheng and Wang, Chao and Zhang, Shuo and Lv, Jiancheng and Feng, Fuli and Chua, Tat-Seng},
  title = {{TAT-QA}: A Question Answering Benchmark on a Hybrid of Tabular and Textual Content in Finance},
  booktitle = {Proceedings of the 59th Annual Meeting of the Association for Computational Linguistics and the 11th International Joint Conference on Natural Language Processing (Volume 1: Long Papers)},
  year = {2021}, pages = {3277--3287}, doi = {10.18653/v1/2021.acl-long.254},
  url = {https://aclanthology.org/2021.acl-long.254/}
}

@inproceedings{convfinqa2022,
  author = {Chen, Zhiyu and Li, Shiyang and Smiley, Charese and Ma, Zhiqiang and Shah, Sameena and Wang, William Yang},
  title = {{ConvFinQA}: Exploring the Chain of Numerical Reasoning in Conversational Finance Question Answering},
  booktitle = {Proceedings of the 2022 Conference on Empirical Methods in Natural Language Processing},
  year = {2022}, pages = {6279--6292}, doi = {10.18653/v1/2022.emnlp-main.421},
  url = {https://aclanthology.org/2022.emnlp-main.421/}
}

@inproceedings{bizbench2024,
  author = {Krumdick, Michael and Koncel-Kedziorski, Rik and Lai, Viet Dac and Reddy, Varshini and Lovering, Charles and Tanner, Chris},
  title = {{BizBench}: A Quantitative Reasoning Benchmark for Business and Finance},
  booktitle = {Proceedings of the 62nd Annual Meeting of the Association for Computational Linguistics (Volume 1: Long Papers)},
  year = {2024}, pages = {8309--8332}, doi = {10.18653/v1/2024.acl-long.452},
  url = {https://aclanthology.org/2024.acl-long.452/}
}

@inproceedings{findabench2025,
  author = {Liu, Shu and Zhao, Shangqing and Jia, Chenghao and Zhuang, Xinlin and Long, ZhaoGuang and Zhou, Jie and Zhou, Aimin and Lan, Man and Chong, Yang},
  title = {{FinDABench}: Benchmarking Financial Data Analysis Ability of Large Language Models},
  booktitle = {Proceedings of the 31st International Conference on Computational Linguistics},
  year = {2025}, pages = {710--725},
  url = {https://aclanthology.org/2025.coling-main.48/}
}

@inproceedings{finlfqa2025,
  author = {Long, Yitao and Hu, Tiansheng and Zhao, Yilun and Cohan, Arman and Zhao, Chen},
  title = {{FinLFQA}: Evaluating Attributed Text Generation of LLMs in Financial Long-Form Question Answering},
  booktitle = {Findings of the Association for Computational Linguistics: EMNLP 2025},
  year = {2025}, pages = {16730--16750}, doi = {10.18653/v1/2025.findings-emnlp.908},
  url = {https://aclanthology.org/2025.findings-emnlp.908/}
}

@misc{wu2023bloomberggpt,
  author = {Wu, Shijie and Irsoy, Ozan and Lu, Steven and Dabravolski, Vadim and Dredze, Mark and Gehrmann, Sebastian and Kambadur, Prabhanjan and Rosenberg, David and Mann, Gideon},
  title = {{BloombergGPT}: A Large Language Model for Finance},
  year = {2023}, eprint = {2303.17564}, archivePrefix = {arXiv}, primaryClass = {q-fin.ST},
  url = {https://arxiv.org/abs/2303.17564}
}

@inproceedings{wang2025alphagpt,
  author = {Wang, Saizhuo and Yuan, Hang and Zhou, Leon and Ni, Lionel and Shum, Heung-Yeung and Guo, Jian},
  title = {{Alpha-GPT}: Human-AI Interactive Alpha Mining for Quantitative Investment},
  booktitle = {Proceedings of the 2025 Conference on Empirical Methods in Natural Language Processing: System Demonstrations},
  year = {2025}, pages = {196--206}, doi = {10.18653/v1/2025.emnlp-demos.14},
  url = {https://aclanthology.org/2025.emnlp-demos.14/}
}

@inproceedings{hu2022lora,
  author = {Hu, Edward J. and Shen, Yelong and Wallis, Phillip and Allen-Zhu, Zeyuan and Li, Yuanzhi and Wang, Shean and Wang, Lu and Chen, Weizhu},
  title = {{LoRA}: Low-Rank Adaptation of Large Language Models},
  booktitle = {International Conference on Learning Representations},
  year = {2022}, url = {https://openreview.net/forum?id=nZeVKeeFYf9}
}

@inproceedings{wang2023selfinstruct,
  author = {Wang, Yizhong and Kordi, Yeganeh and Mishra, Swaroop and Liu, Alisa and Smith, Noah A. and Khashabi, Daniel and Hajishirzi, Hannaneh},
  title = {{Self-Instruct}: Aligning Language Models with Self-Generated Instructions},
  booktitle = {Proceedings of the 61st Annual Meeting of the Association for Computational Linguistics (Volume 1: Long Papers)},
  year = {2023}, pages = {13484--13508}, doi = {10.18653/v1/2023.acl-long.754},
  url = {https://aclanthology.org/2023.acl-long.754/}
}

@inproceedings{zelikman2022star,
  author = {Zelikman, Eric and Wu, Yuhuai and Mu, Jesse and Goodman, Noah D.},
  title = {{STaR}: Bootstrapping Reasoning With Reasoning},
  booktitle = {Advances in Neural Information Processing Systems},
  volume = {35}, year = {2022}, url = {https://proceedings.neurips.cc/paper_files/paper/2022/hash/639a9a172c044fbb64175b5fad42e9a5-Abstract-Conference.html}
}

@inproceedings{hsieh2023distill,
  author = {Hsieh, Cheng-Yu and Li, Chun-Liang and Yeh, Chih-Kuan and Nakhost, Hootan and Fujii, Yasuhisa and Ratner, Alexander and Krishna, Ranjay and Lee, Chen-Yu and Pfister, Tomas},
  title = {Distilling Step-by-Step! Outperforming Larger Language Models with Less Training Data and Smaller Model Sizes},
  booktitle = {Findings of the Association for Computational Linguistics: ACL 2023},
  year = {2023}, pages = {8003--8017}, doi = {10.18653/v1/2023.findings-acl.507},
  url = {https://aclanthology.org/2023.findings-acl.507/}
}

@inproceedings{madaan2023selfrefine,
  author = {Madaan, Aman and Tandon, Niket and Gupta, Prakhar and Hallinan, Skyler and Gao, Luyu and Wiegreffe, Sarah and Alon, Uri and Dziri, Nouha and Prabhumoye, Shrimai and Yang, Yiming and others},
  title = {{Self-Refine}: Iterative Refinement with Self-Feedback},
  booktitle = {Advances in Neural Information Processing Systems},
  year = {2023}, url = {https://proceedings.neurips.cc/paper_files/paper/2023/hash/91edff07232fb1b55a505a9e9f6c0ff3-Abstract-Conference.html}
}

@inproceedings{yuan2024selfreward,
  author = {Yuan, Weizhe and Pang, Richard Yuanzhe and Cho, Kyunghyun and Li, Xian and Sukhbaatar, Sainbayar and Xu, Jing and Weston, Jason E.},
  title = {Self-Rewarding Language Models},
  booktitle = {Proceedings of the 41st International Conference on Machine Learning},
  series = {Proceedings of Machine Learning Research}, volume = {235}, pages = {57905--57923}, year = {2024},
  url = {https://proceedings.mlr.press/v235/yuan24d.html}
}

@inproceedings{shi2025alphaforge,
  author = {Shi, Hao and Song, Weili and Zhang, Xinting and Shi, Jiahe and Luo, Cuicui and Ao, Xiang and Arian, Hamid and Seco, Luis Angel},
  title = {{AlphaForge}: A Framework to Mine and Dynamically Combine Formulaic Alpha Factors},
  booktitle = {Proceedings of the AAAI Conference on Artificial Intelligence},
  volume = {39}, pages = {12524--12532}, year = {2025},
  doi = {10.1609/aaai.v39i12.33365},
  url = {https://ojs.aaai.org/index.php/AAAI/article/view/33365}
}

@inproceedings{fintextqa2024,
  author = {Chen, Jian and Zhou, Peilin and Hua, Yining and Xin, Loh and Chen, Kehui and Li, Ziyuan and Zhu, Bing and Liang, Junwei},
  title = {{FinTextQA}: A Dataset for Long-form Financial Question Answering},
  booktitle = {Proceedings of the 62nd Annual Meeting of the Association for Computational Linguistics (Volume 1: Long Papers)},
  year = {2024}, pages = {6025--6047}, doi = {10.18653/v1/2024.acl-long.328},
  url = {https://aclanthology.org/2024.acl-long.328/}
}

@inproceedings{docfinqa2024,
  author = {Reddy, Varshini and Koncel-Kedziorski, Rik and Lai, Viet Dac and Krumdick, Michael and Lovering, Charles and Tanner, Chris},
  title = {{DocFinQA}: A Long-Context Financial Reasoning Dataset},
  booktitle = {Proceedings of the 62nd Annual Meeting of the Association for Computational Linguistics (Volume 2: Short Papers)},
  year = {2024}, pages = {445--458}, doi = {10.18653/v1/2024.acl-short.42},
  url = {https://aclanthology.org/2024.acl-short.42/}
}

@misc{mukherjee2023orca,
  author = {Mukherjee, Subhabrata and Mitra, Arindam and Jawahar, Ganesh and Agarwal, Sahaj and Palangi, Hamid and Awadallah, Ahmed},
  title = {{Orca}: Progressive Learning from Complex Explanation Traces of {GPT}-4},
  year = {2023}, eprint = {2306.02707}, archivePrefix = {arXiv}, primaryClass = {cs.CL},
  url = {https://arxiv.org/abs/2306.02707}
}
\end{document}